\pdfoutput=1
\documentclass{article}
\usepackage{iclr2027_conference,times}
\usepackage{amsmath,amssymb,booktabs,longtable,array,graphicx}
\usepackage{float}
\usepackage{xcolor}
\usepackage{hyperref}
\definecolor{paperlinkblue}{RGB}{38,110,166}
\hypersetup{colorlinks=true,citecolor=paperlinkblue,linkcolor=paperlinkblue,urlcolor=paperlinkblue}
\usepackage{url}
\makeatletter
\g@addto@macro\UrlBreaks{\do\_\do\/\do\-\do\.}
\makeatother
\newcolumntype{L}[1]{>{\raggedright\arraybackslash}p{#1}}
\newcolumntype{R}[1]{>{\raggedleft\arraybackslash}p{#1}}

\iclrfinalcopy

\title{ZeroSync: Learning Motion Matching\\from Paired Relative Timestamp Shifts}
\author{Yangfan Xu, Lilian Zhang, Wenqi Wu, Jun Mao}

\begin{document}
\maketitle

\begin{abstract}
Estimating unknown time offsets between heterogeneous sensors requires matching motion observed at different rates and with varying reliability. Sparse or repeated motion can produce ambiguous alignment peaks, making fixed correlation scores unreliable. We introduce ZeroSync, which learns temporal matching through controlled timestamp shifts in a common motion representation. Sensor-specific front ends convert observations into angular-velocity sequences for a shared scoring network. Shifting only one stream in time preserves the recorded motion and supplies supervision without absolute clock labels. Two applications of the shared estimator, termed branches, refine component- and block-specific correlations; the known shift supervises their relative offset distribution. A confidence head learns recovery success from examples with sufficient motion and quality, and from negative examples with artificially zeroed motion. At evaluation, the difference between refined branch offsets estimates the correction that reverses the injected shift. Experiments on camera--IMU and LiDAR--IMU robot recordings show that learned residual scoring improves paired recovery without confidence selection. The improvement persists when each sequence receives equal weight within its test dataset, transfers across scoring backbones and unseen datasets, and restores downstream visual--inertial and LiDAR--inertial odometry under large injected timing delays. These findings support learning a shared motion-matching rule across sensor pairs from known relative timing changes.
\end{abstract}

\section{Introduction}
Mobile robots combine camera or LiDAR measurements with an IMU for state estimation~\citep{qin2018vins,shan2020liosam,xu2022fastlio2}. Timestamp mismatches associate observations with the wrong inertial intervals, motivating temporal calibration~\citep{qin2018temporal}. Our application goal is to estimate unknown sensor time offsets. We study how to learn the underlying motion-matching rule without absolute hardware-clock labels.

Rotational motion provides a common signal across sensors. Cameras and LiDAR estimate rotation between observations, while gyroscopes measure angular velocity directly. Prior work estimates timing jointly with spatial calibration or visual--inertial states~\citep{furgale2013,li2014,taylor2016,qin2018temporal}; motion-based synchronization also uses correlation and window-level reliability assessment~\citep{faizullin2021,wodtko2024}. We study learned matching when the motion evidence is sparse or ambiguous.

Frame and scan rotations summarize motion over intervals, whereas gyroscopes sample angular velocity more densely. Tracking failures, repeated turns, and weak motion can produce ambiguous correlation peaks. We test whether learning from separate motion components and temporal blocks improves matching over their fixed average.

For example, repeated turns can produce several correlation peaks: an incorrect time shift can align one turn with another. Different components and time blocks may support different candidates, so their fixed average can rank a competing peak above the desired correspondence. Correlation remains an informative motion prior; the challenge is scoring ambiguous candidates from heterogeneous observations.

ZeroSync uses controlled timestamp shifts as supervision for learning this matching rule. Sensor-specific front ends convert observations into angular-velocity sequences in a common body frame. We duplicate a recorded window and shift only the non-reference timestamps, keeping motion values and the IMU reference unchanged. The estimated offset should change by the injected shift. This trains the response of the matcher to timing changes without requiring the original offset as a label.

Shared branches learn bounded corrections to the mean correlation, extending learning over explicit matching hypotheses~\citep{kendall2017,chang2018psm,teed2020} to sensor timing. Paired supervision targets the relative offset distribution, while a confidence head predicts recovery success. Our evaluation measures the known offset change from the difference between branch estimates, rather than accuracy against an absolute clock reference.

We formulate supervision from known timestamp shifts separately from its scoring architecture. ZeroSync implements this principle with a shared residual scorer over component- and block-specific correlations. We evaluate relative recovery across sensor pairs and sampling conditions, with repeated-training, alternative-backbone, and downstream odometry comparisons.

\section{Related Work}
\paragraph{Temporal calibration from sensor motion.}
Temporal calibration is often integrated with spatial calibration~\citep{furgale2013,taylor2016} or visual--inertial state estimation~\citep{li2014,qin2018temporal}. ZeroSync assumes known rotational extrinsics and learns motion-matching scores without jointly estimating scene geometry or extrinsic parameters. Closed-form standalone temporal calibration also targets embedded VIO~\citep{benveniste2026}; ZeroSync instead learns shared camera/LiDAR motion scoring from controlled shifts.

Correlation is a classical approach to delay estimation~\citep{knapp1976}. \mbox{Twist-n-Sync} optimizes correlations of high-rate gyroscope signals~\citep{faizullin2021}. \citet{wodtko2024} use rotational motion in sliding windows to estimate time-varying offsets, assess uncertainty, and correct timestamps. We build on motion-based synchronization by learning how to score component- and block-specific correlations. Our comparisons evaluate external methods on shared motion inputs under the protocol described below.

\paragraph{Learned fusion and extrinsic calibration.}
SelectFusion learns reliability-aware fusion under sensor degradation and temporal misalignment~\citep{chen2025selective}. L2Calib uses reinforcement learning for spatial $\mathrm{SE}(3)$ extrinsics under weak excitation~\citep{li2025l2calib}. These address complementary fusion and calibration tasks; ZeroSync explicitly predicts timestamp corrections with known rotational extrinsics.

\paragraph{Learning over matching volumes.}
GC-Net and PSMNet learn over stereo cost volumes~\citep{kendall2017,chang2018psm}; RAFT uses correlations to update optical flow~\citep{teed2020}. ZeroSync applies this principle to candidate time offsets, learning corrections to a fixed motion-correlation prior. Comparisons with the residual disabled isolate the contribution of learned scoring under the same readout.

\paragraph{Supervision from temporal relationships.}
Temporal structure can provide training signals without semantic annotations. Shuffle and Learn learns visual representations by verifying frame order~\citep{misra2016shuffle}. ZeroSync uses timestamp shifts of known magnitude to supervise the relationship between two offset distributions. A separate confidence objective predicts recovery success, including on examples with erased motion.

\section{Method}\label{sec:preliminaries}\label{sec:method}
\begin{figure}[!t]
\centering
\includegraphics[width=\linewidth]{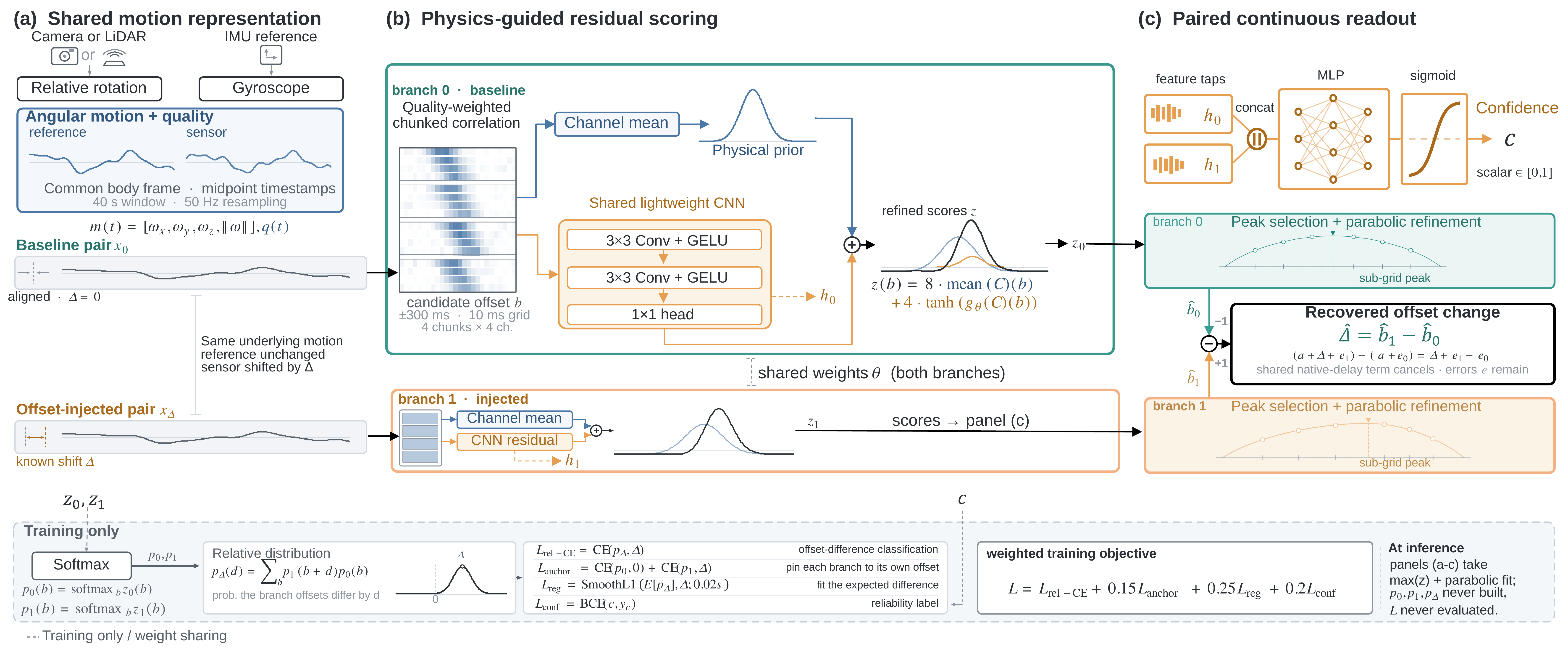}
\caption{ZeroSync overview. (a) Camera or LiDAR motion and an IMU reference form an original pair and a timestamp-shifted pair. The underlying observations remain unchanged. (b) A shared estimator adds a learned residual to quality-weighted correlation scores. (c) Refined branch peaks yield the recovered offset change; branch features also predict confidence. The bottom band shows the relative, anchor, regression, and confidence losses used only during training (Section~\ref{sec:training}). Camera and LiDAR are alternative inputs; curves and volumes are schematic.}
\label{fig:method-overview}
\end{figure}

ZeroSync learns matching from controlled timing changes. A branch is one application of the shared estimator. Figure~\ref{fig:method-overview}(a) constructs original and timestamp-shifted inputs (Sections~\ref{sec:representation}--\ref{sec:task}); (b) scores candidate corrections (Sections~\ref{sec:correlation}--\ref{sec:scoring}); and (c) refines and subtracts branch offsets (Section~\ref{sec:readout}). The bottom band shows training losses (Section~\ref{sec:training}).

\subsection{From heterogeneous observations to motion sequences}\label{sec:representation}
Let $r$ be the IMU reference and $s$ a camera or LiDAR rigidly attached to the same robot. Known rotational extrinsics map their motion into a common body frame. Each front end produces $\mathcal M_s=\{(t_i,\omega_s(t_i),q_s(t_i))\}_i$, containing timestamps, angular velocities, and quality scores. Camera motion uses Shi--Tomasi features~\citep{shi1994}, pyramidal Lucas--Kanade tracking, and RANSAC essential-matrix rotation recovery. Recordings configured as near-pure rotation use a calibrated homography. LiDAR motion uses ICP/GICP registration between adjacent scans~\citep{segal2009}. For relative rotation $R_{i\rightarrow i+1}$ and sensor-to-body rotation $R_{Bs}$, we compute
\begin{equation}
\omega_s(\bar t_i)=R_{Bs}\,
\frac{\operatorname{Log}(R_{i\rightarrow i+1}^{-1})^\vee}{t_{i+1}-t_i},
\qquad \bar t_i=\frac{t_i+t_{i+1}}{2}.
\label{eq:motion}
\end{equation}
The inverse follows the front-end convention; $(\cdot)^\vee$ maps the matrix logarithm to a rotation vector. Equation~\ref{eq:motion} approximates midpoint angular velocity, with error under varying motion. IMU readings retain their acquisition timestamps.

Quality is a deterministic front-end weight stored with the extracted motion. For an accepted camera pair with $N_{\rm tr}$ tracked features and $N_{\rm in}$ geometric inliers (requiring at least 20 detected/tracked features and 8 inliers), we define $r_{\rm in}=N_{\rm in}/\max(N_{\rm tr},1)$, $r_{\rm tr}=\min(N_{\rm tr}/100,1)$, and $r_{\rm sharp}=\min(\operatorname{Var}(\operatorname{Laplacian}(I_a))/100,1)$, giving $q_s=\operatorname{clip}(r_{\rm in}r_{\rm tr}r_{\rm sharp},0,1)$. Accepted LiDAR registrations (requiring fitness $F\geq F_{\min}$, default $F_{\min}=0.3$, voxel size 0.3 m, $d_{\max}=1.5$ m) receive $q_s=\operatorname{clip}[F\exp(-E/\max(d_{\max},10^{-9})),0,1]$ from correspondence fitness $F$, inlier RMSE $E$, and correspondence distance $d_{\max}$; rejected camera or LiDAR estimates receive zero quality and nonfinite angular motion. IMU quality is $q_r=\mathbf1[\omega_r\text{ has three finite components}]$ after optional low-pass filtering (third-order, 20 Hz cutoff when below Nyquist) and body-frame rotation. Pose-derived training motion uses $q_s=\mathbf1[t_{i+1}>t_i]$.

We use four motion channels, $v_s(t)=[\omega_{s,x},\omega_{s,y},\omega_{s,z},\|\omega_s\|_2]^\top$: the components retain direction, while the norm supplies angular-speed evidence. Figure~\ref{fig:method-overview}(a) supplies angular motion and quality to the shared matcher; images and point clouds are used only by their respective front ends.

\subsection{Shifting one motion sequence to construct supervision}\label{sec:task}
Before constructing supervision, a deterministic quality-weighted angular-speed correlation estimate (50 Hz reference interpolation, $\pm300$ ms search at 2 ms spacing, requiring at least 20 valid samples and 25\% overlap) compensates the native sensor delay relative to the IMU. It defines the starting time coordinates, not a measured clock reference.

The original input $x$ contains one reference--sensor pair of motion sequences, labeled $x_0$ in Figure~\ref{fig:method-overview}(a). We duplicate it to form $x_\Delta$, changing only sensor timestamps to $t'_s=t_s-\Delta$. Motion values and quality scores stay attached to the same samples, and the IMU sequence is unchanged. Thus, the shifted input depicts the same recorded motion, not motion captured at a later physical time. If $t_r=t_s+\beta$ initially, then $t_r=t'_s+(\beta+\Delta)$ after the transformation.

For a matcher $f_\theta$ that returns a branch offset, the recovered timestamp change is
\begin{equation}
\widehat\Delta=f_\theta(x_\Delta)-f_\theta(x).
\label{eq:pair}
\end{equation}
Here $\Delta$ is the known increase in the required correction, following the timestamp convention above. For $\Delta=+100$ ms, sensor timestamps move 100 ms earlier and the required correction increases by 100 ms. Both branches may retain an unknown common delay, but their required corrections differ by the known $\Delta$. We use constant offsets with zero clock drift and evaluate injected changes within $\pm200$ ms.

Let $T_\Delta x=x_\Delta$ denote the one-stream timestamp transformation above. The supervision requires $f_\theta(T_\Delta x)-f_\theta(x)\approx\Delta$, independently of the choice of scoring backbone. The estimator must expose a trainable offset output or candidate scores; valid overlap must be handled after shifting. Our relative-distribution loss uses candidate probabilities, whereas an offset-regression model would require an adapted loss. Relative consistency alone does not determine an absolute clock reference.

We linearly resample 40 s windows at 50 Hz. Queries outside the first and last finite source timestamps receive zero output and an invalid mask, while interpolated quality is clipped to $[0,1]$ and multiplied by its validity mask. Each motion channel is median-centered and scaled by its interquartile range over valid samples, with standard deviation as a fallback and a $10^{-6}$ floor. Values are clipped to $[-8,8]$; invalid samples are filled with zero and excluded through quality weights. This controls outliers and scale differences before correlation.

\subsection{Comparing motion under candidate time corrections}\label{sec:correlation}
For each branch, panel (b) asks which candidate correction makes the two motion traces agree. Let $u_r(t_n)$ and $u_s(t_n)$ denote the normalized four-channel signals. A candidate $b_j$ assigns sensor time $t_s$ to reference time $t_s+b_j$. We therefore compare reference motion at $t_n$ with sensor motion interpolated at $t_n-b_j$. The grid $\mathcal B=\{-0.30,-0.29,\ldots,0.30\}$ s contains $J=61$ branch candidates. This search grid differs from the $\pm200$ ms injected-change range. Each comparison receives a pointwise reliability weight
\begin{equation}
w_{nj}=q_r(t_n)\,q_s(t_n-b_j)\,m_{nj},
\label{eq:quality-weight}
\end{equation}
where $m_{nj}$ is one within valid interpolation support and zero otherwise. A low quality score in either stream reduces the contribution of that time point.

For each of $K=4$ contiguous blocks $\mathcal T_k$ and channel $d$, write $x_{nd}=u_{r,d}(t_n)$ and $y_{ndj}=u_{s,d}(t_n-b_j)$. Weighted means center the signals within each block:
\begin{equation}
W_{kj}=\max\left(\sum_{n\in\mathcal T_k}w_{nj},\eta\right),\quad
\mu^r_{kdj}=\frac{\sum_{n\in\mathcal T_k}w_{nj}x_{nd}}{W_{kj}},\quad
\mu^s_{kdj}=\frac{\sum_{n\in\mathcal T_k}w_{nj}y_{ndj}}{W_{kj}}.
\label{eq:weighted-means}
\end{equation}
Weights and overlap depend on $b_j$, making the means candidate-dependent. The weighted correlation is
\begin{equation}
C_{kdj}=\frac{\sum_{n\in\mathcal T_k}w_{nj}(x_{nd}-\mu^r_{kdj})(y_{ndj}-\mu^s_{kdj})}
{\max\!\left(\sqrt{\sum_{n\in\mathcal T_k}w_{nj}(x_{nd}-\mu^r_{kdj})^2
\sum_{n\in\mathcal T_k}w_{nj}(y_{ndj}-\mu^s_{kdj})^2},\eta\right)}.
\label{eq:corr}
\end{equation}
The denominator normalizes by the variation in both signals; $\eta=10^{-6}$ prevents division by zero. Correlations are clipped to $[-1,1]$. Four time blocks and four motion channels produce 16 curves, each with 61 candidate scores. These form $C\in\mathbb R^{16\times1\times J}$; the singleton axis represents the fixed zero-drift setting. Keeping the curves separate preserves evidence that would be lost by averaging them immediately.

\subsection{Learning a shared residual scoring rule}\label{sec:scoring}
Panel (b) starts from a deterministic score and learns an adjustment to it. The original and shifted inputs produce volumes $C_0$ and $C_1$, processed by the same network. For either volume $C$, two padded $3\times3$ convolutions with 32 channels and GELU activations produce $H_\theta(C)\in\mathbb R^{32\times1\times J}$. A $1\times1$ head $g_\theta$ predicts one residual per candidate. We add it to the mean correlation and define the training probabilities by softmax:
\begin{equation}
\bar C_j=\frac{1}{16}\sum_{k,d}C_{kdj},\qquad
z_j=8\bar C_j+4\tanh g_\theta(C)_j,\qquad
p(b_j)=\frac{\exp z_j}{\sum_{\ell=1}^{J}\exp z_\ell}.
\label{eq:residual}
\end{equation}
In Eq.~\ref{eq:residual}, disabling the residual gives Prior only. Each residual score mixes all 16 curves over five offset bins ($\pm20$ ms), while global peak selection compares all 61 candidates. The local receptive field therefore does not bound the selectable correction. Figure~\ref{fig:method-overview}(b) denotes branch scores by $z_0,z_1$ and features by $h_0,h_1$ ($H_0,H_1$ below).

The compact CNN has 13,921 scoring parameters (138,914 including confidence). Paired supervision also supports alternative backbones; Section~\ref{sec:ablations-downstream} compares their MAE and parameter counts with fixed inputs, prior, losses, and readout. Larger scorers can further improve precision, whereas the compact CNN limits model size for integration.

For repeated turns, competing candidates $b$ and $b+\epsilon$ may receive inconsistent support across components and blocks. The residual can rerank them using the separate curves. A known timestamp shift $\Delta$ creates a second input, and the losses below reward a predicted correction change of $\Delta$ without absolute correct-peak labels.

\subsection{Supervising offset recovery and confidence}\label{sec:training}
The bottom band of Figure~\ref{fig:method-overview} explains how the known shift trains the shared scorer. A candidate $b$ in the original branch and $b+\delta$ in the shifted branch jointly support an offset change $\delta$. Instead of choosing one peak during training, we sum the probability of every candidate pair supporting that change:
\begin{equation}
p_\Delta(\delta)=\sum_{b\in\mathcal B}p_1(b+\delta)p_0(b),
\qquad
\bar\delta=\sum_{\delta\in\mathcal B-\mathcal B}\delta\,p_\Delta(\delta).
\label{eq:relative}
\end{equation}
Values outside $\mathcal B$ have zero probability. The relative distribution has $2J-1$ entries at 10 ms spacing, with expected change $\bar\delta$. Offset supervision uses observable windows that pass motion-excitation and quality thresholds. For each such window,
\begin{align}
\ell_{\rm off}={}&-\log p_\Delta(\Delta)
+0.15[-\log p_0(0)-\log p_1(\Delta)]\nonumber\\
&+0.25\operatorname{SmoothL1}(\bar\delta/0.02,\Delta/0.02).
\label{eq:offsetloss}
\end{align}
Equation~\ref{eq:offsetloss} implements the figure's $L_{\rm rel-CE}$, $L_{\rm anchor}$, and $L_{\rm reg}$ with weights $1$, $0.15$, and $0.25$. The anchors target $0$ and $\Delta$ in precompensated coordinates, without independent clock labels. Regression supervises the expected relative change at a 0.02 s scale; evaluation instead refines branch peaks.

The confidence path in panel (c) predicts whether the paired estimate is within 10 ms of the injected change. We flatten and concatenate $H_0$ and $H_1$, then apply an MLP with a 32-unit hidden layer, GELU, and sigmoid output $c_i$. Its target is $y_i=o_i\mathbf1[|\widetilde\Delta_i-\Delta_i|\leq\tau_c]$, with $\tau_c=0.01$ s. Here $o_i$ marks an observable window, and $\widetilde\Delta_i$ is the detached, unclipped difference of refined branch peaks. An observable window requires motion-magnitude standard deviation at least 0.01 and mean quality at least 0.05 on each of the valid reference, original-sensor, and shifted-sensor segments. Artificial motion erasure occurs with probability 0.1, removing all four motion channels while retaining quality channels and setting $o_i=0$. These examples train confidence without an offset target. With whole-window weights $a_i$, the batch objective is
\begin{equation}
\mathcal L=
\frac{\sum_i a_i o_i\,\ell_{{\rm off},i}}{\max(\sum_i a_i o_i,\eta)}
+0.2\frac{\sum_i a_i\,\operatorname{BCE}(c_i,y_i)}{\max(\sum_i a_i,\eta)}.
\label{eq:loss}
\end{equation}
Equation~\ref{eq:loss} averages offset loss over observable windows and $L_{\rm conf}$ over all windows, including erased examples. Whole-window weights $a_i$ differ from pointwise weights in Eq.~\ref{eq:quality-weight}. Confidence ranks windows without changing offset estimates.

\paragraph{Training protocol.}
We train with AdamW (effective batch size 768 via two-step accumulation of 384-pair micro-batches, learning rate $5\times10^{-6}$, weight decay $10^{-4}$, gradient clipping at 5, two warmup epochs followed by a cosine schedule down to $10^{-6}$ over 80 epochs). Each epoch samples 56,000 paired windows; LiDAR sources receive sampling weight 2 (others 1), and LiDAR pairs with $|\Delta|\geq100$ ms receive loss weight $a_i=2$ (others 1). Score scales are fixed at 8/4, and loss weights 0.15/0.25/0.2 were selected on validation. Checkpoints are selected by validation MAE. Multi-seed results below summarize seeds 0, 1, 2, and 42 (80 epochs, 5,840 updates each), with sample standard deviations ($\mathrm{ddof}=1$) reported as subscripts.

\subsection{Recovering motion-sequence timing}\label{sec:readout}
At evaluation, panel (c) reads offsets directly from the branch scores, without computing the training distributions or losses. For each branch, we select its highest-scoring candidate, $i=\arg\max_j z_j$. A three-point parabolic fit refines that grid peak at spacing $h=0.01$ s:
\begin{equation}
D_i=z_{i-1}-2z_i+z_{i+1},\qquad
\hat\beta=b_i+h\,\operatorname{clip}\left(
\frac{z_{i-1}-z_{i+1}}{2D_i},-\tfrac12,\tfrac12\right).
\label{eq:readout}
\end{equation}
Boundary indices are clamped to the nearest interior index before fitting; displacement is zero when $D_i\geq-10^{-6}$. Subtracting the refined offsets gives $\widehat\Delta$ in Eq.~\ref{eq:pair}; evaluation reports $\widehat\Delta_{\rm eval}=\operatorname{clip}(\widehat\Delta,-0.2,0.2)$ s.

The corrected timestamps are $t_s^{\rm restored}=t'_s+\widehat\Delta_{\rm eval}$. Exact recovery restores the pre-injection timestamps without changing angular velocities. We evaluate the resulting timing error, $\widehat\Delta_{\rm eval}-\Delta$.

To distinguish relative recovery from absolute calibration, write the branch estimates as $a+e_0$ and $a+\Delta+e_1$. Their difference is $\Delta+e_1-e_0$, as shown in panel (c). The shared delay $a$ cancels, while branch-specific errors remain. This paired evaluation measures recovery of the injected timing change; absolute calibration requires an independent timing reference.

\section{Experiments}\label{sec:experiments}
We test residual scoring, deterministic baselines, sampling rates, confidence selection, backbone transfer, and downstream odometry on camera--IMU and LiDAR--IMU recordings.

\subsection{Sensor pairs and evaluation protocol}\label{sec:setup}
\paragraph{Robot recordings and data splits.}
Camera--IMU evaluation uses 10 EuRoC~\citep{burri2016} sequences: MH\_01\_easy through MH\_04\_difficult (S01--S04), V1\_01\_easy through V1\_03\_difficult (S05--S07), and V2\_01\_easy through V2\_03\_difficult (S08--S10). LiDAR--IMU evaluation uses 6 urban M2DGR~\citep{yin2022} sequences (street\_01, street\_04, street\_06, street\_07, street\_08, street\_09 as S11--S16) and 5 off-road RELLIS-3D~\citep{jiang2021} sequences (00000--00004 as S17--S21). The same scoring network processes both sensor pairs, each with an IMU reference.

Training uses TartanAir~\citep{wang2020} P000/P001 (pose-derived motion) and M2DGR rotation\_01, street\_02, and street\_03; validation uses TartanAir P002 and M2DGR street\_05. One MS$^2$~\citep{shin2023} camera--IMU sequence (2021-08-06-10-59-33, 5,600 windows) provides an additional transfer evaluation.

\paragraph{From recordings to test pairs.}
Before motion extraction, we decimate camera observations to approximately 20, 10, 5, and 2 Hz and LiDAR observations to 10, 5, and 2 Hz. Sections~\ref{sec:representation}--\ref{sec:task} describe extraction, precompensation, and pair construction. Resampling 40 s windows at 50 Hz does not restore removed observations; decimation also changes the rotation-estimation intervals.

Every method estimates offsets for the original and shifted inputs; their difference is compared with the known injection. The rate sweep and matched-grid tests inject offsets at 10 ms spacing within $\pm200$ ms and search within $\pm300$ ms. Matched-grid comparisons use 10 ms candidate spacing for all methods. Continuous-offset tests vary weighted L1 spacing from 10 to 1 ms. We exclude 1 Hz settings and recordings with native-delay estimates near the search boundary.

The rate sweep covers 21 sequences and 73 sequence--rate configurations. The pooled study contains 25,900 windows (350 per configuration for 72 configurations and 700 for S17 at 10 Hz), including 23,889 non-erased windows and 2,011 erased windows; at 70\% coverage it retains 18,130 windows. A separate five-point matched-grid comparison uses 700 windows per operating point (retaining 490 at 70\% coverage): S01/S02 and S11/S15 at 2 Hz, and S17 at 10 Hz. Continuous-offset comparisons draw 700 windows at stride eight from 5,600 predictions per point and retain 490 with fixed membership across L1 search resolutions.

\paragraph{Baselines and matched inputs.}
We compare angular-speed correlation, weighted vector L2, Huber, weighted and unweighted L1, the upstream Basalt alignment objective~\citep{usenko2020}, \mbox{Twist-n-Sync}~\citep{faizullin2021}, and GCC-PHAT~\citep{knapp1976}. Weighted L1 is our quality-weighted, interpolated absolute-deviation implementation (\texttt{basalt\_l1}), distinct from upstream Basalt. It compares the three raw angular-velocity axes over the full 40 s window using quality weights and linear interpolation, without block decomposition, median/IQR normalization, or sub-grid refinement, requiring at least 20 valid query points and positive weight sum. Basalt uses a nearest-sample objective with 20 ms readout granularity on 50 Hz signals; \mbox{Twist-n-Sync} raises exceptions in 134 of 1,400 calls per operating point, where nonfinite paired outputs receive a zero-change fallback. Methods share motion inputs but retain their own interpolation, refinement, and invalid-output handling; equal grid spacing therefore does not imply equal computational cost. Full versus Prior only isolates learning with identical preprocessing, correlation volumes, candidate grid, and readout.

Within each experiment, methods receive identical input pairs and motion erasures. Primary comparisons retain all windows; selective prediction retains the top 70\% within each source, ranked by ZeroSync confidence. Test motion erasure occurs with probability 0.1: after interpolation and normalization, it zeros all four motion channels of the IMU and both sensor inputs while retaining timestamps, quality, and support. These serve as unobservable confidence negatives.

\paragraph{Metrics.}
For absolute offset-change error $e_j=|\widehat\Delta_{{\rm eval},j}-\Delta_j|$ and retained set $\mathcal S$, we report
\begin{equation}
\kappa=\frac{|\mathcal S|}{N},\qquad
\mathrm{MAE}_{\mathcal S}=\frac{1}{|\mathcal S|}\sum_{j\in\mathcal S} e_j,\qquad
F_\tau=\frac{1}{|\mathcal S|}\sum_{j\in\mathcal S}\mathbf1[e_j\geq\tau].
\end{equation}
MAE is reported in ms and $F_{10}$ in percent. At 2 Hz, sequence-level comparisons use the lowest rival $F_{10}$. Results are descriptive because windows may overlap.

\subsection{Recovery across camera--IMU and LiDAR--IMU pairs}\label{sec:residual-results}
Full and Prior only use identical windows, correlation volumes, and peak readout. Prior only disables the learned residual and differs from the angular-speed Correlation baseline. For the original seed-42 checkpoint, across all 25,900 windows, pooled MAE is 8.581 ms for Full, 8.704 ms for Prior only, and 9.447 ms for weighted L1 (Table~\ref{tab:selector}).

The 2,011 motion-erased windows yield zero paired change for all estimators because both branches have zero motion evidence, giving the same pooled MAE of 96.171 ms (1,936 failures, contributing roughly 7.47 ms to all-window MAE). On all 23,889 non-erased windows, the four-seed Full mean reduces MAE by 10.25\% relative to Prior only and 43.95\% relative to weighted L1 (Table~\ref{tab:nonerased}). This subset uses only the synthetic-erasure flag, without observability or confidence filtering.

\begin{table}[!htbp]\centering
\caption{Offset-change recovery without confidence selection on all 23,889 non-erased windows across 73 configurations. The upper block pools windows; Full entries are four-seed means with sample standard deviations as subscripts. The lower block retains seed-42 MAE averaged equally over rates within each sequence and then over sequences in each group. Lower is better.}\label{tab:nonerased}
\begin{tabular*}{\linewidth}{@{\extracolsep{\fill}}lrrr@{}}
\toprule
Metric & Full & Prior only & Weighted L1 \\
\midrule
\multicolumn{4}{@{}l}{Window-weighted pooled results (Full: four seeds)} \\
MAE (ms) & $\mathbf{1.203}_{0.005}$ & 1.341 & 2.147 \\
$F_{10}$ (\%) & $\mathbf{1.661}_{0.021}$ & 1.74 & 10.51 \\
\midrule
\multicolumn{4}{@{}l}{Sequence-equal MAE (ms) by sensor pair and environment (seed 42)} \\
Camera--IMU & \textbf{1.094} & 1.196 & 1.941 \\
Urban LiDAR--IMU & \textbf{1.570} & 1.733 & 1.878 \\
Off-road LiDAR--IMU & \textbf{1.132} & 1.312 & 3.062 \\
\bottomrule
\end{tabular*}
\end{table}

With evaluation windows fixed, four training seeds (0, 1, 2, and 42) yield non-erased MAE of 1.2036, 1.1963, 1.2056, and 1.2079 ms (mean $1.2033_{0.0050}$ ms) and $F_{10}$ of 1.68\%, 1.67\%, 1.66\%, and 1.63\% (mean $1.661_{0.021}\%$), versus 1.3407 ms and 1.741\% for Prior only. All four seeds improve both MAE and $F_{10}$. For the original checkpoint, MAE improves in 70 of 73 configurations; in an expanded 5,053-window-per-configuration check, it improves in 71 of 73 configurations and 20 of 21 sequences. Extending the pooled comparison to all five internal deterministic objectives confirms that Full achieves the lowest pooled MAE and $F_{10}$ on both all-window and non-erased populations (Table~\ref{tab:pooled-internal}).

\begin{table}[!htbp]\centering
\caption{Pooled internal comparisons without confidence selection across 73 configurations. Each entry is MAE (ms) / $F_{10}$ (\%). Full entries are four-seed means with sample standard deviations as subscripts; all-window Full and Prior-only entries combine the 23,889 non-erased windows with the 2,011 erased windows.}\label{tab:pooled-internal}
\begin{tabular*}{\linewidth}{@{\extracolsep{\fill}}lrr@{}}
\toprule
Method & All windows & Non-erased windows \\
\midrule
Full & $\mathbf{8.577}_{0.005}$ / $\mathbf{9.007}_{0.020}$ & $\mathbf{1.203}_{0.005}$ / $\mathbf{1.661}_{0.021}$ \\
Prior only & 8.704 / 9.081 & 1.341 / 1.741 \\
Weighted L1 & 9.447 / 17.166 & 2.147 / 10.507 \\
Huber & 9.447 / 17.189 & 2.146 / 10.532 \\
Unweighted L1 & 9.593 / 17.514 & 2.305 / 10.884 \\
L2 & 9.876 / 18.653 & 2.612 / 12.119 \\
Correlation & 10.400 / 18.243 & 3.180 / 11.675 \\
\bottomrule
\end{tabular*}
\end{table}

To ensure large datasets or high-rate sequences do not dominate the pooled average, Table~\ref{tab:macro} reports sequence-equal macro averages (averaging equally over tested rates within each sequence and then over sequences within each dataset). Full achieves lower macro MAE and $F_{10}$ than both Prior only and weighted L1 across EuRoC (camera--IMU), M2DGR (urban LiDAR--IMU), and RELLIS-3D (off-road LiDAR--IMU) in both populations. Full has the highest error on urban LiDAR recordings; because these groups differ in scenes, motion, and sampling rates, errors cannot be attributed to sensor modality alone.

\begin{table}[!htbp]\centering
\caption{Sequence-equal macro MAE (ms) / $F_{10}$ (\%) across tested rates without confidence selection (seed 42). Bold denotes the lowest value for each metric within a row.}\label{tab:macro}
\begin{tabular*}{\linewidth}{@{\extracolsep{\fill}}llrrr@{}}
\toprule
Dataset & Population & Full & Prior only & Weighted L1 \\
\midrule
EuRoC & All & \textbf{8.409 / 8.450} & 8.503 / 8.464 & 9.191 / 16.157 \\
 & Non-erased & \textbf{1.094 / 1.107} & 1.196 / 1.122 & 1.941 / 9.458 \\
M2DGR & All & \textbf{8.849 / 10.587} & 8.999 / 10.762 & 9.133 / 15.984 \\
 & Non-erased & \textbf{1.570 / 3.423} & 1.733 / 3.612 & 1.878 / 9.271 \\
RELLIS-3D & All & \textbf{8.610 / 9.086} & 8.776 / 9.467 & 10.390 / 21.429 \\
 & Non-erased & \textbf{1.132 / 1.672} & 1.312 / 2.085 & 3.062 / 15.055 \\
\bottomrule
\end{tabular*}
\end{table}

The improvement also holds at stricter error tolerances. On the 23,889 non-erased windows for the original seed-42 checkpoint without confidence selection, Table~\ref{tab:fine-tolerance} shows relative failure-rate reductions of 13.65\%, 15.04\%, and 19.22\% at 1, 2, and 5 ms, while median absolute error drops from 0.312 to 0.264 ms and the 90th percentile from 3.601 to 2.957 ms. On S15 at 2 Hz, reanalysis of existing records with the standard checkpoint gives MAE 3.075 versus 3.196 ms (a 3.79\% reduction) and 59 versus 70 failures on the same 980 non-erased windows selected by Full confidence (70\% coverage).

\begin{table}[!htbp]\centering
\caption{Fine-tolerance failure rates for the original seed-42 checkpoint on all 23,889 non-erased windows without confidence selection. Failure means absolute offset-change error at least the stated threshold.}\label{tab:fine-tolerance}
\begin{tabular*}{\linewidth}{@{\extracolsep{\fill}}lrrr@{}}
\toprule
Threshold & Prior failure (\%) & Full failure (\%) & Relative reduction (\%)\\
\midrule
1 ms & 27.10 & 23.40 & 13.65\\
2 ms & 16.51 & 14.02 & 15.04\\
5 ms & 6.36 & 5.14 & 19.22\\
10 ms & 1.74 & 1.63 & 6.25\\
\bottomrule
\end{tabular*}
\end{table}

\subsection{Full-coverage comparison with deterministic alignment}\label{sec:full-results}
Across the five operating points, ZeroSync has the lowest $F_{10}$ among nine matchers on all 700 windows, including motion erasures (Table~\ref{tab:fullcoverage-f10}). Failures decrease by 3.86--11.43 percentage points relative to weighted L1. MAE rankings differ: weighted L1 leads on S02 and S11/S15, while ZeroSync leads on S01 and S17 (Table~\ref{tab:fullcoverage-mae}). ZeroSync has lower MAE and $F_{10}$ than all three external implementations (GCC-PHAT, \mbox{Twist-n-Sync}, and Basalt) under this shared-input protocol.

\begin{table}[!htbp]\centering
\caption{Full-coverage $F_{10}$ (\%) for all nine methods, with 700 windows per point and no confidence filtering. S01/S02/S11/S15: 2 Hz; S17: 10 Hz. Lower is better; column minima are bold.}\label{tab:fullcoverage-f10}
\begin{tabular*}{\linewidth}{@{\extracolsep{\fill}}lrrrrr@{}}
\toprule
 & \multicolumn{2}{c}{Camera--IMU} & \multicolumn{2}{c}{Urban LiDAR--IMU} & Off-road LiDAR--IMU \\
\cmidrule(lr){2-3}\cmidrule(lr){4-5}\cmidrule(l){6-6}
Method & S01 & S02 & S11 & S15 & S17 \\
\midrule
ZeroSync & \textbf{12.71} & \textbf{12.00} & \textbf{14.57} & \textbf{16.86} & \textbf{9.14} \\
Correlation & 29.86 & 29.14 & 28.14 & 37.57 & 16.29 \\
L2 & 26.43 & 24.86 & 27.14 & 45.29 & 17.43 \\
Huber & 24.14 & 25.57 & 26.43 & 37.86 & 16.86 \\
Weighted L1 & 24.14 & 23.14 & 18.43 & 21.86 & 14.86 \\
Unweighted L1 & 25.57 & 23.43 & 21.43 & 28.29 & 15.00 \\
GCC-PHAT & 90.57 & 86.71 & 88.71 & 87.14 & 47.29 \\
Twist-n-Sync & 64.14 & 62.86 & 70.43 & 68.29 & 54.43 \\
Basalt & 39.71 & 41.14 & 36.57 & 38.43 & 33.43 \\
\bottomrule
\end{tabular*}
\end{table}

\begin{table}[!htbp]\centering
\caption{Full-coverage MAE (ms) on the same 700 windows per operating point as Table~\ref{tab:fullcoverage-f10}. Lower is better; column minima are bold.}\label{tab:fullcoverage-mae}
\begin{tabular*}{\linewidth}{@{\extracolsep{\fill}}lrrrrr@{}}
\toprule
 & \multicolumn{2}{c}{Camera--IMU} & \multicolumn{2}{c}{Urban LiDAR--IMU} & Off-road LiDAR--IMU \\
\cmidrule(lr){2-3}\cmidrule(lr){4-5}\cmidrule(l){6-6}
Method & S01 & S02 & S11 & S15 & S17 \\
\midrule
ZeroSync & \textbf{12.228} & 13.045 & 12.551 & 13.124 & \textbf{10.206} \\
Correlation & 13.871 & 13.957 & 16.071 & 19.314 & 11.314 \\
L2 & 14.200 & 13.571 & 13.843 & 17.471 & 11.471 \\
Huber & 13.114 & 13.343 & 13.414 & 15.986 & 11.400 \\
Weighted L1 & 12.900 & \textbf{12.814} & \textbf{12.086} & \textbf{12.714} & 11.214 \\
Unweighted L1 & 13.557 & 13.257 & 12.657 & 13.886 & 11.229 \\
GCC-PHAT & 95.886 & 83.457 & 94.986 & 95.957 & 18.900 \\
Twist-n-Sync & 26.614 & 26.087 & 32.708 & 39.487 & 19.355 \\
Basalt & 16.086 & 16.314 & 15.429 & 15.829 & 14.571 \\
\bottomrule
\end{tabular*}
\end{table}

On the same five operating points at 70\% coverage ranked by ZeroSync confidence (490 shared windows per point), ZeroSync also attains the lowest $F_{10}$ across all nine methods (Table~\ref{tab:ext}): 0.61\% and 1.02\% on camera--IMU (S01, S02), 3.88\% and 6.12\% on urban LiDAR--IMU (S11, S15), and 0.00\% on off-road LiDAR--IMU (S17), outperforming both internal objectives and external alignment implementations.

\begin{table}[!htbp]\centering
\caption{Matched 10 ms search grid: $F_{10}$ (\%, lower is better) on a shared 70\% confidence-selected population (490 windows per point). S15, S11, S01, S02: 2 Hz; S17: 10 Hz. Basalt and Twist-n-Sync use upstream implementations on shared motion inputs.}\label{tab:ext}
\begin{tabular*}{\linewidth}{@{\extracolsep{\fill}}lrrrrr@{}}
\toprule
Method & S15 & S11 & S01 & S02 & S17 \\
\midrule
ZeroSync & \textbf{6.12} & \textbf{3.88} & \textbf{0.61} & \textbf{1.02} & \textbf{0.00} \\
Correlation & 28.16 & 17.76 & 22.65 & 19.18 & 8.57 \\
L2 & 35.31 & 16.73 & 12.86 & 11.02 & 10.82 \\
Huber & 28.37 & 17.55 & 11.22 & 12.45 & 9.80 \\
Weighted L1 & 13.67 & 8.57 & 13.67 & 10.41 & 8.16 \\
Unweighted L1 & 18.78 & 12.45 & 12.65 & 10.82 & 8.37 \\
GCC-PHAT & 86.73 & 87.55 & 89.59 & 84.69 & 41.22 \\
Twist-n-Sync & 67.14 & 67.14 & 60.82 & 61.43 & 51.02 \\
Basalt & 29.80 & 30.41 & 31.43 & 34.08 & 25.92 \\
\bottomrule
\end{tabular*}
\end{table}

\subsection{Selective prediction across sensors and sampling rates}\label{sec:selective}
Selective comparisons use the same windows for every method, ranked by ZeroSync confidence. The subset is therefore model-dependent; Sections~\ref{sec:residual-results}--\ref{sec:full-results} report results without confidence selection.

\begin{figure}[!htbp]
\centering
\includegraphics[width=0.9\linewidth]{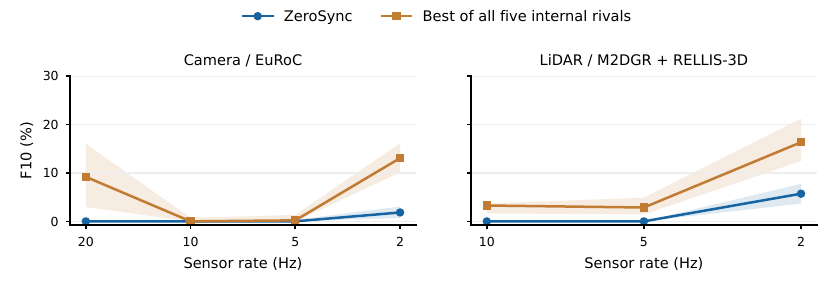}
\caption{Sampling-rate sensitivity at 70\% coverage ranked by ZeroSync confidence. Lines show median $F_{10}$; bands show across-sequence interquartile ranges. The rival envelope takes the minimum over the five internal deterministic objectives per configuration. Camera and LiDAR panels contain 10 and 11 sequences.}
\label{fig:sequence-advantage}
\end{figure}

Figure~\ref{fig:sequence-advantage} compares ZeroSync with the lowest failure rate among all five internal deterministic objectives at each configuration across the 73 sequence--rate sweep. Table~\ref{tab:seq} reports every method and all 21 sequences at the challenging 2 Hz rate under this 70\% coverage rule.

At 2 Hz and 70\% coverage, ZeroSync lowers $F_{10}$ relative to the best internal rival on all 10 camera sequences and 10 of 11 LiDAR sequences (Table~\ref{tab:seq}). Reductions range from 2.85 to 27.35 percentage points. Median $F_{10}$ is approximately 1.84\% for camera--IMU, 7.14\% for urban LiDAR--IMU, and 3.67\% for off-road LiDAR--IMU, versus 13.06\%, 12.45\%, and 22.04\% for the rival envelope. On S13, Correlation instead achieves 6.53\%, compared with 8.16\% for ZeroSync.

\begin{table}[!htbp]\centering
\caption{Sequence comparison at 2 Hz on the shared 70\% confidence-selected subset across all 21 sequences. Entries are $F_{10}$ (\%, lower is better); the lowest value in each row is bold. External baselines are compared on the five-point population in Tables~\ref{tab:fullcoverage-f10}--\ref{tab:ext}.}\label{tab:seq}
\begingroup
\renewcommand{\arraystretch}{1.12}
\setlength{\tabcolsep}{4pt}
\begin{tabular*}{\linewidth}{@{\extracolsep{\fill}}lrrrrrr@{}}
\toprule
ID & Correlation & L2 & Huber & Weighted L1 & L1 & ZeroSync \\
\midrule
\multicolumn{7}{@{}l}{\textit{EuRoC}} \\
S01 & 22.45 & 14.29 & 13.88 & 13.47 & 12.24 & \textbf{0.41} \\
S02 & 19.18 & 9.80 & 11.43 & 9.39 & 10.20 & \textbf{1.63} \\
S03 & 16.73 & 17.14 & 17.14 & 13.88 & 17.14 & \textbf{2.04} \\
S04 & 20.41 & 10.61 & 9.80 & 9.80 & 10.61 & \textbf{1.63} \\
S05 & 11.43 & 7.76 & 9.39 & 10.61 & 8.16 & \textbf{0.00} \\
S06 & 23.27 & 40.41 & 16.73 & 15.51 & 38.37 & \textbf{3.27} \\
S07 & 16.33 & 37.96 & 24.90 & 24.08 & 40.41 & \textbf{8.16} \\
S08 & 20.82 & 13.88 & 11.02 & 12.24 & 14.29 & \textbf{0.00} \\
S09 & 22.45 & 20.41 & 19.18 & 17.55 & 20.82 & \textbf{2.45} \\
S10 & 38.37 & 37.55 & 35.51 & 34.29 & 44.49 & \textbf{6.94} \\
\midrule
\multicolumn{7}{@{}l}{\textit{M2DGR}} \\
S11 & 15.51 & 17.96 & 17.96 & 7.76 & 12.65 & \textbf{3.67} \\
S12 & 13.88 & 10.61 & 10.20 & 15.92 & 14.69 & \textbf{7.35} \\
S13 & \textbf{6.53} & 10.61 & 10.20 & 12.24 & 11.43 & 8.16 \\
S14 & 35.10 & 30.61 & 22.45 & 16.33 & 17.55 & \textbf{8.16} \\
S15 & 28.98 & 34.29 & 25.71 & 14.69 & 20.00 & \textbf{5.71} \\
S16 & 40.41 & 33.47 & 26.12 & 20.41 & 26.53 & \textbf{6.94} \\
\midrule
\multicolumn{7}{@{}l}{\textit{RELLIS-3D}} \\
S17 & 15.51 & 14.69 & 15.92 & 21.63 & 21.22 & \textbf{3.67} \\
S18 & 22.04 & 25.31 & 27.76 & 23.67 & 25.31 & \textbf{3.67} \\
S19 & 25.71 & 24.90 & 29.80 & 35.10 & 34.29 & \textbf{8.98} \\
S20 & 19.18 & 19.59 & 21.63 & 23.27 & 23.67 & \textbf{2.04} \\
S21 & 26.53 & 26.12 & 28.98 & 26.12 & 26.53 & \textbf{4.90} \\
\bottomrule
\end{tabular*}
\endgroup
\end{table}

At 5 and 10 Hz, ZeroSync records no threshold failures on the tested LiDAR sequences under the same coverage rule. A camera rival with zero failures outperforms ZeroSync on S07 at 5 and 10 Hz (0.41\% for ZeroSync) and S06 at 5 Hz (0.41\% for ZeroSync). Camera baselines also show elevated failures at 20 Hz, reflecting the coupled effect of observation spacing and rotation-estimation intervals.

\paragraph{Challenging alignment conditions.}
Repeated motion creates competing peaks; sparse sampling can omit brief turns; tracking or registration failures make evidence uneven. Quality weighting and component/block correlations retain informative evidence for learned residual scoring. In an exploratory 400-window non-erased RELLIS-3D subgroup at 2 Hz selected by the lowest quartile of the Prior-only separated-peak gap, Full reduces MAE from 3.935 to 3.290 ms and $F_{10}$ from 11.75\% to 7.00\% (correcting 26 prior failures while introducing 7; grid-peak MAE without sub-grid refinement drops from 5.525 to 3.800 ms). Missing motion remains unobservable; confidence selection changes coverage rather than restoring information.

\paragraph{Coverage and selector comparisons.}
Full has the lowest pooled MAE under full coverage and all four 70\% selection rules (Table~\ref{tab:selector}). Confidence selection reduces its MAE from 8.581 to 1.008 ms, whereas random selection gives 8.726 ms. This reduction reflects a change in retained windows, distinct from the residual gain on matched windows. When artificial erasures are removed before reranking with model-free input selectors (16,715 retained windows across 73 configurations), Full still outperforms Prior only and weighted L1 under both motion excitation (1.131 vs.\ 1.255 and 2.077 ms) and input quality (1.134 vs.\ 1.282 and 2.183 ms), with the same ordering on every dataset.

\begin{table}[!htbp]\centering
\caption{Window-weighted pooled MAE (ms) across 73 configurations. No selection retains all 25,900 windows; the other rows retain 70\% (18,130 windows). Prior only disables the residual.}\label{tab:selector}
\begin{tabular*}{\linewidth}{@{\extracolsep{\fill}}lrrrr@{}}
\toprule
Selector & $n$ & Full & Prior only & Weighted L1 \\
\midrule
none (100\% of windows) & 25900 & \textbf{8.581} & 8.704 & 9.447 \\
model confidence & 18130 & \textbf{1.008} & 1.145 & 2.025 \\
motion excitation (model-free) & 18130 & \textbf{8.355} & 8.470 & 9.230 \\
input quality (model-free) & 18130 & \textbf{8.275} & 8.413 & 9.243 \\
random control & 18130 & \textbf{8.726} & 8.851 & 9.584 \\
\bottomrule
\end{tabular*}
\end{table}

\begin{figure}[!htbp]
\centering
\includegraphics[width=0.75\linewidth,trim=0bp 16bp 0bp 0bp,clip]{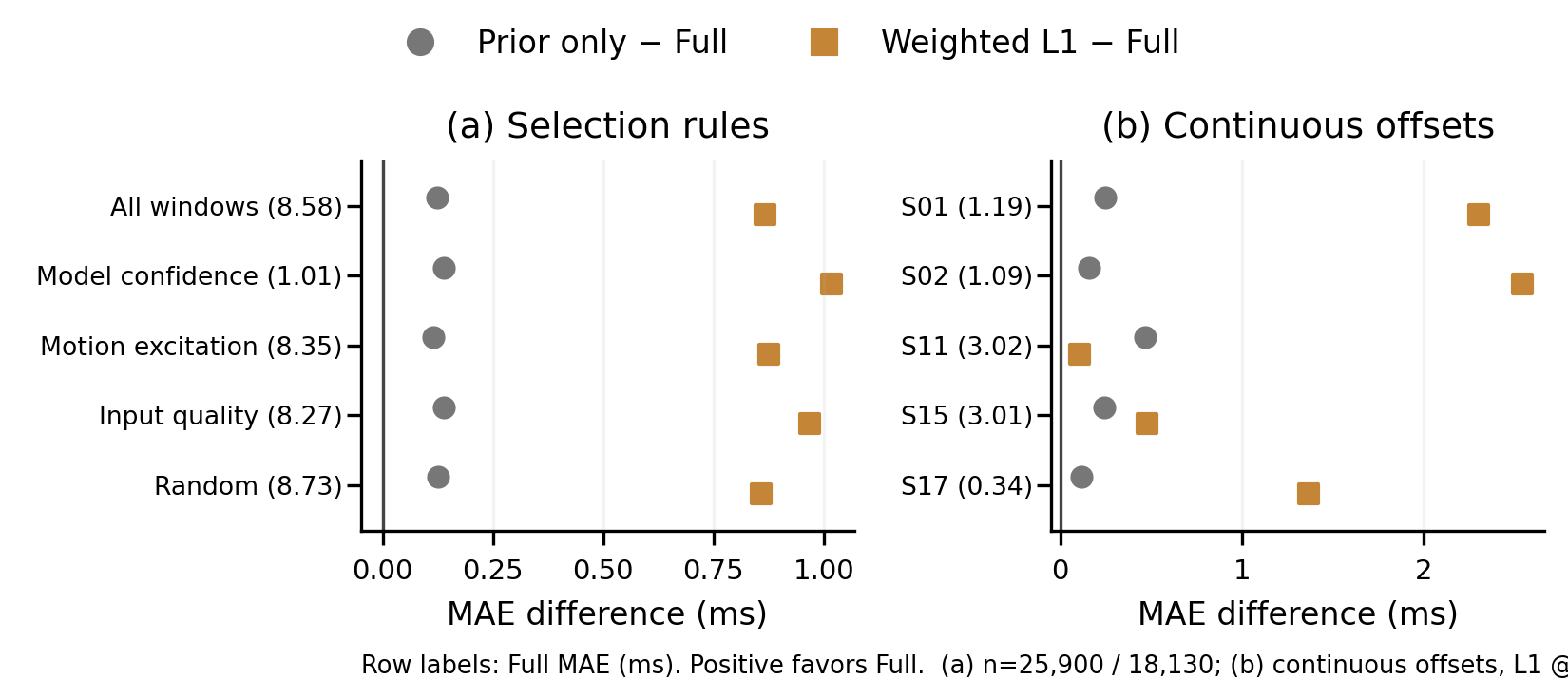}
\caption{MAE differences favoring Full when positive; parentheses give Full MAE (ms). (a) Pooled selectors (Table~\ref{tab:selector}). (b) Continuous offsets, 70\% confidence coverage, 1 ms L1 (Table~\ref{tab:continuous}). Points are aggregates; panel scales and populations differ.}
\label{fig:residual-gains}
\end{figure}

Figure~\ref{fig:residual-gains} summarizes the residual and L1 comparisons for these populations and the continuous-offset test. Furthermore, on cached S15 windows at 2 Hz and 70\% coverage, two label-free prior-peak selectors (normalized top-two logit gap and 20 ms separated-peak gap, computed purely from Prior-only correlation logits) retain MAE reductions of 10.38\% and 3.41\% relative to Prior only, with lower $F_{10}$ (Table~\ref{tab:peak-selection}). The residual benefit therefore persists without learned confidence selection.

\begin{table}[!htbp]\centering
\caption{Model-free prior-peak selection on S15 at 2 Hz and 70\% coverage ($n=490$ per selector). Lower is better; bold compares Full with Prior only within each selector, not across subsets.}\label{tab:peak-selection}
\begin{tabular*}{\linewidth}{@{\extracolsep{\fill}}lrrrr@{}}
\toprule
& \multicolumn{2}{c}{MAE (ms)} & \multicolumn{2}{c}{$F_{10}$ (\%)} \\
\cmidrule(lr){2-3}\cmidrule(l){4-5}
Selector & Full & Prior only & Full & Prior only \\
\midrule
Learned confidence & \textbf{2.976} & 3.264 & \textbf{6.122} & 8.163 \\
Prior top-two gap & \textbf{3.714} & 4.144 & \textbf{8.776} & 10.204 \\
Prior separated peak (20 ms) & \textbf{3.297} & 3.413 & \textbf{7.143} & 7.551 \\
\bottomrule
\end{tabular*}
\end{table}

\subsection{Continuous offsets and fine deterministic search}\label{sec:continuous-search}
We sample offsets continuously and uniformly within $\pm200$ ms, independently of the model grid. S01/S02 and S11/S15 use 2 Hz inputs; S17 uses 10 Hz. Table~\ref{tab:continuous} compares Full, Prior only, and weighted L1 across the complete 10, 5, 2, and 1 ms search-spacing sweep under 70\% confidence selection (with retained window membership fixed across L1 resolutions).

\begin{table}[!htbp]\centering
\caption{Continuous-injection MAE (ms) / $F_{10}$ (\%) at 70\% coverage (490 windows per point) across weighted L1 search resolutions. Bold marks minima for each metric within a row, including ties. Runs differ from Table~\ref{tab:ext}.}\label{tab:continuous}
\begin{tabular*}{\linewidth}{@{\extracolsep{\fill}}lrrrrrr@{}}
\toprule
Point & Full & Prior only & L1, 10 ms & L1, 5 ms & L1, 2 ms & L1, 1 ms \\
\midrule
S01 & \textbf{1.187} / \textbf{0.4} & 1.432 / 0.8 & 4.288 / 5.5 & 3.373 / 3.7 & 3.466 / 5.5 & 3.487 / 4.9 \\
S02 & \textbf{1.093} / \textbf{0.8} & 1.253 / \textbf{0.8} & 4.209 / 5.7 & 3.581 / 5.7 & 3.638 / 6.1 & 3.634 / 5.9 \\
S11 & \textbf{3.019} / 5.1 & 3.487 / 6.5 & 4.179 / 6.9 & 3.249 / \textbf{4.5} & 3.081 / 5.5 & 3.126 / 5.5 \\
S15 & \textbf{3.007} / \textbf{5.7} & 3.247 / 6.9 & 4.508 / 7.1 & 3.660 / 6.3 & 3.534 / 6.5 & 3.485 / \textbf{5.7} \\
S17 & \textbf{0.341} / \textbf{0.0} & 0.457 / \textbf{0.0} & 3.989 / 3.3 & 2.459 / \textbf{0.0} & 1.778 / \textbf{0.0} & 1.705 / \textbf{0.0} \\
\bottomrule
\end{tabular*}
\end{table}

At 70\% coverage, Full achieves the lowest MAE at all five operating points, even against 1 ms weighted L1 search. On S11, 5 ms L1 has lower $F_{10}$ (4.5\% versus 5.1\%); 1 ms L1 ties Full on S15 (5.7\%), and 5--1 ms L1 tie Full on S17 (0.0\%). Refining L1 from 10 to 1 ms increases its recorded runtime by $9.44\times$ (from 199 s to 1,879 s in the comparison run), whereas ZeroSync keeps a fixed 10 ms candidate grid with parabolic sub-grid readout.

\subsection{Ablations, backbone transfer, and downstream estimation}\label{sec:ablations-downstream}
\paragraph{Residual ablation and cross-dataset transfer.}
Table~\ref{tab:ablation} isolates the learned residual across S15, canonical S03+S11, and unseen MS$^2$ camera--IMU transfer (5,600 windows). Disabling the residual degrades MAE across all conditions; on non-erased MS$^2$ windows, the four-seed Full mean reduces MAE by 25.14\% (from 2.059 to $1.542_{0.092}$ ms). We also compare the residual CNN against a separately trained pointwise $1\times1$ scorer on the canonical test and MS$^2$ generalization splits: Full lowers all-window MAE from 12.098 to 11.886 ms on test and from 12.330 to 11.744 ms on generalization (and at 70\% coverage from 1.942 to 1.727 ms and 1.966 to 1.327 ms), supporting local neighborhood aggregation over candidate offsets.

\begin{table}[!htbp]\centering
\caption{Residual ablation: MAE (ms) across S15, canonical S03+S11, and unseen MS$^2$ transfer. S03+S11 and MS$^2$ Full entries are four-seed means with sample standard deviations as subscripts; S15 uses the original checkpoint. Reductions use unrounded means.}\label{tab:ablation}
\begingroup
\renewcommand{\arraystretch}{1.12}
\setlength{\tabcolsep}{4pt}
\begin{tabular*}{\linewidth}{@{\extracolsep{\fill}}lrrr@{}}
\toprule
Test condition & No residual & Full model & Reduction \\
\midrule
\multicolumn{4}{@{}l}{\textit{A. Observable S15 / non-erased canonical and MS$^2$ windows}} \\
S15: standard & 0.506 & \textbf{0.399} & 21.1\% \\
S15: identifiable & 0.503 & \textbf{0.397} & 21.1\% \\
S03 + S11 & 2.142 & $\mathbf{1.999}_{0.075}$ & 6.67\% \\
MS$^2$: transfer & 2.059 & $\mathbf{1.542}_{0.092}$ & 25.14\% \\
\midrule
\multicolumn{4}{@{}l}{\textit{B. All windows}} \\
S15: standard & 10.646 & \textbf{10.550} & 0.9\% \\
S15: identifiable & 0.503 & \textbf{0.397} & 21.1\% \\
S03 + S11 & 12.081 & $\mathbf{11.952}_{0.067}$ & 1.07\% \\
MS$^2$: transfer & 12.318 & $\mathbf{11.855}_{0.083}$ & 3.76\% \\
\bottomrule
\end{tabular*}
\endgroup
\end{table}

\paragraph{Transfer across scoring backbones.}
Because timestamp-shift supervision specifies how an estimator should respond to controlled timing shifts rather than a specific network, we test replacing the compact CNN scorer while keeping the 16-channel correlation volume, prior, losses, confidence head (124,993 parameters), and peak readout fixed. Table~\ref{tab:architecture-transfer} compares single-seed (seed 42) non-erased MAE on supplementary MH03, street\_01, and MS$^2$ evaluations. The compact 13,921-parameter CNN outperforms Prior only on all three sequences, while larger backbones ($11.5\times$--$24.7\times$ parameters) yield further precision gains: the multiscale CNN reduces MH03 MAE by 65.74\% (to 0.207 ms), the deep residual CNN reduces street\_01 MAE by 32.69\% (to 2.209 ms), and the optimized wide residual CNN reduces MS$^2$ MAE by 69.46\% (to 0.433 ms).

\begin{table}[!htbp]\centering
\caption{Scoring-backbone comparison on supplementary non-erased MH03, street\_01, and MS$^2$ evaluations (MAE in ms, seed 42). Parameter counts exclude the shared 124,993-parameter confidence head; ratios are relative to the compact CNN. Transformer* uses a zero-initialized output head without absolute positional encoding.}\label{tab:architecture-transfer}
\begin{tabular*}{\linewidth}{@{\extracolsep{\fill}}lrrrrr@{}}
\toprule
Scorer & Parameters & Ratio & MH03 & street\_01 & MS$^2$\\
\midrule
Prior only & 0 & -- & 0.711 & 3.608 & 2.059\\
Original compact CNN & 13,921 & 1.00$\times$ & 0.603 & 3.282 & 1.418\\
Multiscale CNN & 193,313 & 13.89$\times$ & \textbf{0.207} & 2.561 & 1.016\\
Deep residual CNN & 231,329 & 16.62$\times$ & 0.679 & \textbf{2.209} & 0.503\\
Transformer* & 343,553 & 24.68$\times$ & 0.549 & 2.477 & 0.666\\
Optimized wide residual CNN & 159,937 & 11.49$\times$ & 0.252 & 3.626 & \textbf{0.433}\\
Wide CNN & 217,665 & 15.64$\times$ & 0.628 & 3.356 & 1.396\\
\bottomrule
\end{tabular*}
\end{table}

\paragraph{Shared-delay sensitivity and anchor ablation.}
A residual shared delay $a$ cancels algebraically in Eq.~\ref{eq:pair}, but branch errors can still vary with $a$. Across $-50$ to $+50$ ms shared delays with confidence reselection, MAE varies little on S01, S02, and S17, whereas $+50$ ms shared delay on S15 raises MAE from 2.976 to 4.111 ms ($F_{10}$ from 6.1\% to 11.6\%). Retraining without the auxiliary anchor term changes mean MAE by $+0.001$ ms over 25 shared-delay conditions (reducing MAE in 15 conditions and increasing it in 10, with largest increase $+0.042$ ms), without proving equivalence; main results retain the anchor.

\paragraph{Direct correction in downstream estimation.}
We evaluate direct timestamp correction on M2DGR street\_08 with three LiDAR--inertial systems (FAST-LIO2, LIO-SAM, DLIO) and three visual--inertial systems (VINS-Mono, VIFT, VINet). Constant delays of $+100$ and $+200$ ms are added to LiDAR or RGB timestamps while IMU timestamps remain unchanged; predicted corrections are added directly to the delayed sensor timestamps without subtracting an unperturbed-recording estimate. Table~\ref{tab:downstream-corrections} shows that ZeroSync leaves smaller remaining injected shifts than Prior only in all four modality/delay conditions (6.55 ms vs.\ 13.64--13.65 ms for LiDAR; 6.67--6.83 ms vs.\ 31.30--31.44 ms for RGB). Across 46 overlapping 40 s single-branch windows on street\_08 without selection, Full also lowers RGB single-branch output standard deviation from 13.74 to 8.26 ms at $+100$ ms and from 13.29 to 7.56 ms at $+200$ ms (while LiDAR spread remains similar at 2.88 vs.\ 2.83 ms).

\begin{table}[!htbp]\centering
\caption{Direct timestamp corrections and remaining injected shifts ($d+c$, in ms) on M2DGR street\_08. A positive injection shifts sensor timestamps later; the predicted correction is added to them.}\label{tab:downstream-corrections}
\begingroup\small\setlength{\tabcolsep}{3pt}
\begin{tabular*}{\linewidth}{@{\extracolsep{\fill}}lrrrrr@{}}
\toprule
Input & Delay & Prior corr. & Prior residual & ZeroSync corr. & ZeroSync residual\\
\midrule
LiDAR & +100 & $-86.363$ & 13.637 & $-93.45$ & 6.55\\
LiDAR & +200 & $-186.351$ & 13.649 & $-193.45$ & 6.55\\
RGB & +100 & $-68.563$ & 31.437 & $-93.33$ & 6.67\\
RGB & +200 & $-168.705$ & 31.295 & $-193.17$ & 6.83\\
\bottomrule
\end{tabular*}\endgroup
\end{table}

Table~\ref{tab:downstream-ate} reports absolute trajectory error (ATE RMSE in metres, without $\mathrm{SE}(3)$ alignment). At $+100$ ms, ZeroSync lowers ATE relative to Prior only for all three VIO systems (VINS-Mono: 10.205 to 9.312 m; VIFT: 17.203 to 16.920 m; VINet: 29.998 to 29.621 m), while LIO results stay close to their original-timestamp values. At $+200$ ms, both Prior only and ZeroSync restore failed DLIO and VINS-Mono runs, and all six ZeroSync ATE values remain within 1.61\% of their original-timestamp baselines; trajectory rankings between Prior only and ZeroSync depend on the system (ZeroSync leads on VINS-Mono at 9.256 vs.\ 10.221 m, whereas Prior only is slightly lower on the three LIO systems, VIFT, and VINet).

\begin{table}[!htbp]\centering
\caption{Downstream ATE RMSE (m) on M2DGR street\_08 without $\mathrm{SE}(3)$ alignment, using the timestamp corrections in Table~\ref{tab:downstream-corrections}. Failure denotes an unsuccessful run.}\label{tab:downstream-ate}
\begingroup\small\setlength{\tabcolsep}{3pt}
\begin{tabular*}{\linewidth}{@{\extracolsep{\fill}}lrrrrr@{}}
\toprule
System & Delay (ms) & Original & Uncorrected & Prior only & ZeroSync\\
\midrule
FAST-LIO2 & +100 & 1.788357 & 1.787677 & 1.765214 & 1.787585\\
LIO-SAM & +100 & 1.668381 & 2.198780 & 1.662510 & 1.653685\\
DLIO & +100 & 1.902835 & 1.894062 & 1.895669 & 1.894252\\
VINS-Mono & +100 & 9.152 & 24.256 & 10.20504 & 9.312\\
VIFT & +100 & 16.842 & 17.884 & 17.203 & 16.920\\
VINet & +100 & 29.739 & 32.125 & 29.998 & 29.621\\
\midrule
FAST-LIO2 & +200 & 1.788357 & 6.520927 & 1.775245 & 1.789510\\
LIO-SAM & +200 & 1.668381 & 4.743356 & 1.672522 & 1.675242\\
DLIO & +200 & 1.902835 & Failure & 1.872254 & 1.886512\\
VINS-Mono & +200 & 9.152 & Failure & 10.2213 & 9.256\\
VIFT & +200 & 16.842 & 26.552 & 17.002 & 17.112\\
VINet & +200 & 29.739 & 48.767 & 29.678 & 29.963\\
\bottomrule
\end{tabular*}\endgroup
\end{table}

\section{Conclusion}\label{sec:conclusion}
ZeroSync learns shared motion matching from paired timestamp shifts and uses the recovered change to correct sequence timing. Residual scoring reduces mean recovery error on fixed windows for both camera--IMU and LiDAR--IMU pairs across sampling rates, tolerances, selectors, and scoring backbones, and restores downstream odometry under large timing perturbations.

\paragraph{Limitations.}
Absolute hardware-clock calibration remains unverified, and downstream trajectory recovery is evaluated on a single sequence (M2DGR street\_08). Evaluation windows may overlap, and shared-delay tests reselect retained subsets. Fine-grid deterministic search remains competitive in $F_{10}$ on some operating points at higher computational cost. Pointwise cross-seed stability and interval-integrated motion matching remain untested.

\subsection*{AI use statement}
Generative AI tools assisted manuscript drafting, revision, translation, LaTeX formatting, and the preparation of figure-generation prompts and the method illustration.

\subsection*{Reproducibility statement}
Sections~\ref{sec:method}--\ref{sec:setup} specify the front-end quality formulas, preprocessing, network architecture, training protocol, and evaluation populations; Section~\ref{sec:experiments} reports all multi-seed, baseline, ablation, backbone-transfer, and downstream odometry results. We plan to release code and experiment configurations.

\bibliography{references}
\bibliographystyle{iclr2027_conference}
\end{document}